\documentclass{article}

\usepackage{arxiv}

\usepackage[utf8]{inputenc} 
\usepackage[T1]{fontenc}    
\usepackage{hyperref}       
\usepackage{url}            
\usepackage{booktabs}       
\usepackage{array}          
\usepackage{amsfonts}       
\usepackage{amssymb}        
\usepackage{nicefrac}       
\usepackage{microtype}      
\usepackage{graphicx}
\usepackage{natbib}
\usepackage{doi}
\usepackage{amsmath}
\usepackage{tikz}           
\usepackage{pgfplots}       
\pgfplotsset{compat=1.17}
\usetikzlibrary{arrows.meta,calc,patterns}
\usepackage{amsmath}
\usepackage{amssymb}
\usepackage{graphicx}
\usepackage{booktabs}
\usepackage{pifont}

\newcommand{\physcheck}{\ding{51}}
\newcommand{\physcross}{\ding{55}}

\definecolor{cDii}{HTML}{0072B2}     
\definecolor{cConly}{HTML}{56B4E9}   
\definecolor{cDi}{HTML}{009E73}      
\definecolor{cCorr}{HTML}{E69F00}    
\definecolor{cCdrop}{HTML}{A6761D}   
\definecolor{cAnchor}{HTML}{D55E00}  
\definecolor{cNophys}{HTML}{CC79A7}  
\definecolor{cDzero}{HTML}{3A3A3A}   
\definecolor{cClim}{HTML}{9A9A9A}    
\tikzset{
    pjfield/.style={draw=black!55, line width=0.3pt, top color=blue!40, bottom color=blue!40, middle color=red!40},
    pics/pjfields/.style n args={3}{code={
        \foreach \j in {#1,...,0} {
            \draw[pjfield] ($(\j*0.8,\j*0.8)+(-#2/2,-#3/2)$) rectangle ++(#2,#3);
        }
    }},
    pics/pjtile/.style n args={2}{code={
        \fill[#2!22, draw=#2!60!black, line width=0.25pt] (-#1,-#1) rectangle (#1,#1);
        \draw[#2!60!black, line width=0.12pt, step=#1/4] (-#1,-#1) grid (#1,#1);
    }},
}
\pgfplotsset{
    pjplot/.style={
        scale only axis,
        tick label style={font=\scriptsize},
        label style={font=\scriptsize},
        title style={font=\scriptsize\bfseries, yshift=-1.2ex},
        axis line style={black!55, line width=0.4pt},
        tick style={black!55, line width=0.4pt},
        major tick length=1.6pt,
        ymajorgrids, grid style={black!10, line width=0.3pt},
        axis lines*=left,
        legend style={font=\scriptsize, draw=none, fill=none, inner sep=1pt, /tikz/every even column/.append style={column sep=2.2mm}},
        legend cell align=left,
        every axis plot/.append style={line width=0.8pt},
        mark size=1.6pt,
        clip=false,
    },
}

\newcolumntype{L}[1]{>{\raggedright\arraybackslash}p{#1}}

\title{PhysCache: Training-Free Physics-Aware KV Cache Compression for Spatiotemporal Forecasting}

\author{
    Keonvin Park \\
    Interdisciplinary Program in Artificial Intelligence \\
    Seoul National University \\
    Seoul, Republic of Korea \\
    \texttt{kbpark16@snu.ac.kr} \\
    \And
    Yeonseok Lee\thanks{Corresponding author.} \\
    \href{https://sling.ai.kr/\#team}{SLING AI Inc.} \\
    Incheon, Republic of Korea \\
    \texttt{ylee@sling.ai.kr} \\
}

\renewcommand{\shorttitle}{PhysCache}

\hypersetup{
pdftitle={PINT-JEPA: Spatiotemporal Physics-Informed Joint-Embedding Predictive Architectures for Scientific Forecasting},
pdfsubject={Physics-informed machine learning; spatiotemporal forecasting},
pdfauthor={Keonvin Park, Yeonseok Lee},
pdfkeywords={Physics-Informed Learning, JEPA, Spatiotemporal Forecasting, Flow Matching, Probabilistic Forecasting, Scientific Machine Learning, World Models},
}

\begin{document}
\maketitle

\begin{abstract}
Transformer-based spatiotemporal forecasting models have demonstrated substantial potential for learning complex physical dynamics, yet their deployment remains constrained by the growing memory and computational costs of key–value (KV) caches during long-horizon autoregressive inference. Existing KV cache compression methods predominantly rely on attention statistics, token recency, or representation redundancy, without explicitly accounting for the physical dynamics underlying spatiotemporal systems. Consequently, these methods may discard physically informative representations that are essential for accurate long-term forecasting.
We propose PhysCache, a training-free physics-aware KV cache compression framework that incorporates physical inductive biases directly into inference-time memory management without modifying model parameters or requiring additional training. PhysCache integrates temporal variations, spatial gradients, governing-equation residuals, and attention-based relevance to identify and retain physically informative tokens under constrained memory budgets. Unlike conventional KV cache compression methods, PhysCache explicitly accounts for the dynamical significance of historical representations, aiming to preserve predictive accuracy and physical consistency while reducing memory consumption and attention computation.
The proposed framework is designed to operate on pretrained causal spatiotemporal Transformers, enabling efficient inference without additional optimization or architectural modification. We establish an evaluation framework across diverse physical systems to investigate accuracy–efficiency trade-offs under varying cache budgets, with particular emphasis on long-horizon forecasting, physical consistency, and computational scalability. By extending physical inductive biases from training-time learning to inference-time resource allocation, PhysCache introduces a new perspective on efficient scientific machine learning, in which physical knowledge guides not only what neural networks learn but also what they remember.
\end{abstract}

\keywords{Physics-Informed Learning, Training-Free Inference, Physics-Aware KV Cache, KV Cache Compression, Spatiotemporal Forecasting, Efficient Inference, Spatiotemporal Transformers, Scientific Machine Learning}

\section{Introduction}
\label{sec:introduction}

Accurate forecasting of complex dynamical systems is a
fundamental challenge across numerous scientific disciplines,
including atmospheric science, climate modeling, fluid dynamics,
and environmental engineering.
Traditional numerical approaches rely on mathematical models
derived from physical principles, often requiring substantial
computational resources to simulate high-dimensional
spatiotemporal dynamics.
Recent advances in scientific machine learning have demonstrated
the potential of data-driven approaches to complement conventional
numerical solvers by learning complex physical processes directly
from observational and simulation data
\cite{raissi2019physics,karniadakis2021physics,
li2021fourier,lu2021learning}.

In particular, physics-informed learning has emerged as a
promising paradigm for incorporating domain knowledge into
neural networks through governing equations, conservation laws,
and physically motivated inductive biases
\cite{raissi2019physics,karniadakis2021physics,
willard2022integrating,wang2023expert}.
Such approaches have demonstrated considerable potential in
improving predictive accuracy, physical consistency, and
generalization across scientific applications.
Meanwhile, recent developments in neural operators and
data-driven weather forecasting have further highlighted the
potential of scalable learning architectures for modeling
high-dimensional physical systems
\cite{li2021fourier,kovachki2023neural,
pathak2022fourcastnet,bi2023accurate,
lam2023learning,nguyen2023climax}.

Transformer-based architectures have become increasingly
important for spatiotemporal forecasting owing to their ability
to capture long-range dependencies and complex interactions
across spatial and temporal dimensions
\cite{vaswani2017attention,zhou2021informer,
wu2021autoformer,zhou2022fedformer,
nie2023time,gao2022earthformer}.
However, their application to long-horizon autoregressive
forecasting introduces substantial computational challenges,
particularly during inference.

Key--value (KV) caching provides a fundamental mechanism for
accelerating autoregressive Transformer inference by storing
previously computed attention keys and values, thereby avoiding
redundant computation.
Nevertheless, conventional full-cache strategies retain all
historical KV representations, resulting in memory requirements
that grow with the number of processed tokens, Transformer
layers, and spatial resolution.
Moreover, each newly generated query must attend to an
increasing number of historical representations, introducing
additional attention computation and memory-access costs.

These challenges become particularly pronounced in
spatiotemporal forecasting, where each temporal observation
may contain numerous spatial tokens representing heterogeneous
physical variables.
Unlike conventional one-dimensional sequence modeling,
spatiotemporal forecasting must accommodate both temporal
history and high-dimensional spatial representations.
Consequently, increasing the forecasting horizon or spatial
resolution can substantially increase inference-time memory
requirements, limiting the practical scalability of scientific
forecasting systems under constrained computational resources.

Recent advances in efficient Transformer inference have
introduced various approaches to mitigating KV cache overhead,
including paged memory management, quantization, token eviction,
attention-based selection, and cache compression
\cite{kwon2023efficient,zhang2023h2o,
liu2023scissorhands,xiao2024streamingllm,
liu2024kivi,li2024snapkv,cai2024pyramidkv,
hooper2024kvquant}.
These approaches have demonstrated the potential of reducing
memory consumption while preserving model performance,
particularly in large language model inference.
Several existing methods also operate without additional
model training, highlighting the practical advantages of
inference-time optimization.

Nevertheless, existing KV cache compression strategies are
predominantly designed around computational or representational
criteria, such as attention magnitude, token recency,
activation statistics, and representation redundancy.
Although these criteria provide useful estimates of token
importance, they do not explicitly characterize the physical
processes governing spatiotemporal evolution.

In scientific forecasting, the predictive significance of a
historical representation may depend not only on its current
attention relevance but also on the underlying physical
dynamics.
For example, localized regions exhibiting rapid temporal
variation, strong spatial gradients, or significant transport
phenomena may contain information that is relevant to future
system evolution, even when their current attention scores
are relatively low.
Conversely, physically less informative representations may
consume substantial cache capacity without providing
commensurate predictive benefits.

Consequently, directly transferring conventional KV cache
compression methods to scientific forecasting may result in
the premature removal of dynamically informative
representations.
This potential mismatch motivates the development of cache
management strategies that explicitly incorporate physical
knowledge into token importance estimation.

Furthermore, improving inference efficiency through model
retraining, architectural redesign, or additional
parameter optimization can introduce substantial
development and computational costs.
A practically desirable approach should therefore be capable
of improving inference-time resource allocation while
preserving the parameters of an already trained forecasting
model.

These observations motivate a fundamental research question:

\begin{quote}
\textit{Can physical knowledge guide what a neural forecasting
model remembers during inference, without requiring
additional model training?}
\end{quote}

To investigate this question, we introduce \textbf{PhysCache},
a training-free physics-aware KV cache compression framework
for efficient spatiotemporal forecasting.
Unlike conventional cache management approaches that primarily
rely on model-internal statistics, PhysCache incorporates
physical inductive biases directly into inference-time
memory allocation.

Specifically, the proposed framework estimates the importance
of spatiotemporal representations by jointly considering
temporal variations, spatial gradients, governing-equation
residuals, and attention-based relevance.
These complementary criteria enable cache selection to account
for both model-dependent predictive relevance and the estimated
physical significance of historical representations.

Under a constrained cache budget, PhysCache selectively retains
high-utility KV representations while removing lower-utility
entries.
Compared with conventional full KV caching, this selective
retention mechanism reduces persistent KV storage and the
number of historical tokens involved in attention computation.
Compared with conventional token eviction strategies operating
under the same memory budget, PhysCache aims to better preserve
physically informative representations, thereby improving the
trade-off between forecasting accuracy, physical consistency,
and computational efficiency.

Importantly, PhysCache operates in a training-free manner.
The proposed cache management policy is applied to an already
trained causal spatiotemporal Transformer without modifying
its learned parameters or requiring additional gradient-based
optimization.
Physical diagnostic calibration and cache policy
hyperparameters are determined using training and validation
data, while the forecasting model remains frozen.
This separation between model learning and cache management
enables PhysCache to function as an inference-time
optimization mechanism for compatible pretrained forecasting
architectures.

The proposed framework therefore establishes a connection
between physics-informed learning and efficient Transformer
inference.
While conventional physics-informed approaches primarily
investigate how physical knowledge can improve the learning
of predictive representations, PhysCache investigates how
the same knowledge can inform their retention under
computational resource constraints.

The main contributions of this work are summarized as follows:

\begin{itemize}

    \item \textbf{Training-free physics-aware inference.}
    We introduce a physics-aware KV cache compression
    framework that operates on pretrained causal
    spatiotemporal Transformers without additional model
    training or parameter modification, extending the role
    of physical inductive biases from training-time learning
    to inference-time resource allocation.

    \item \textbf{Physically informed cache importance.}
    We propose a token importance estimation mechanism that
    integrates temporal variations, spatial gradients,
    governing-equation residuals, and attention-based
    relevance to identify dynamically informative
    representations that may be overlooked by conventional
    cache eviction strategies.

    \item \textbf{Budget-constrained cache compression.}
    We formulate physics-aware KV cache selection as a
    constrained memory allocation problem, enabling
    selective retention of historical representations
    while reducing persistent cache storage and
    attention computation during autoregressive inference.

    \item \textbf{Accuracy--efficiency evaluation.}
    We establish a systematic evaluation framework for
    comparing PhysCache with conventional full-cache and
    compressed-cache strategies across diverse physical
    systems, investigating forecasting accuracy, physical
    consistency, cache memory consumption, inference
    latency, and computational throughput under varying
    memory budgets.

\end{itemize}

By bridging scientific machine learning and efficient
Transformer inference, PhysCache introduces a complementary
perspective on physics-informed artificial intelligence,
in which physical knowledge guides not only what neural
networks learn, but also what they remember during inference.

\section{Methodology}
\label{sec:methodology}

\subsection{Problem Formulation}

We consider autoregressive forecasting of a dynamical field
$\mathbf{X}_t\in\mathbb{R}^{C\times H\times W}$, where $C$
denotes the number of physical variables and $H\times W$
represents the spatial grid.
Given a historical sequence of length $L$, the objective
is to predict $K$ future physical fields under a constrained
inference-time memory budget:
\begin{equation}
\widehat{\mathbf{X}}_{t+1:t+K}
=
f_{\theta}(\mathbf{X}_{t-L+1:t};B),
\end{equation}
where $B$ denotes the maximum number of historical
tokens retained per attention layer.

During autoregressive rollout, the forecasting model
conditions exclusively on historical observations and
its own predictions, without accessing future
ground-truth observations.

Conventional full key--value (KV) caching retains all
historical representations, resulting in increasing
memory consumption and attention computation as the
forecasting horizon grows.
Although existing cache compression strategies alleviate
this limitation, their token selection mechanisms
predominantly rely on attention statistics, token recency,
or representation redundancy.

We introduce \textbf{PhysCache}, a training-free
physics-aware KV cache compression framework that
incorporates physical inductive biases directly into
inference-time memory management.

The objective is to identify a compact subset of historical
representations that preserves physically informative
dynamical structures while satisfying a predefined
computational memory budget.

Importantly, the proposed framework operates on a
pretrained causal spatiotemporal Transformer without
modifying its learned parameters or requiring
additional gradient-based optimization.

\subsection{Overview of PhysCache}

\begin{figure*}[t]
    \centering
    \includegraphics[width=\textwidth]
    {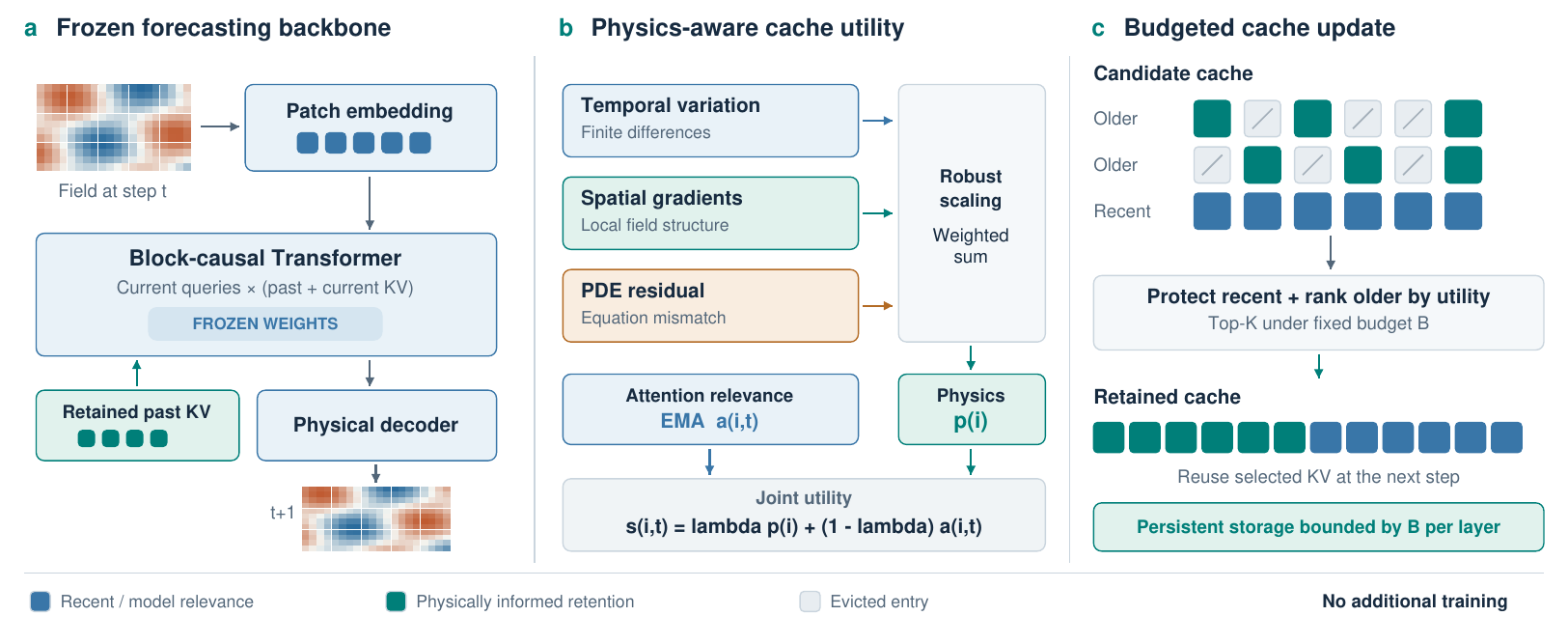}
    \caption{
    Overview of the proposed training-free PhysCache
    framework.
    (a) A pretrained block-causal spatiotemporal
    Transformer autoregressively forecasts physical
    fields using cached and current patch representations.
    (b) Physical diagnostics and accumulated attention
    relevance are integrated to estimate cache utility.
    (c) Recent representations are protected, while
    historical entries are selectively retained under
    a constrained memory budget.
    The forecasting backbone remains frozen throughout
    inference.
    Field maps and retention patterns are schematic
    illustrations.
    }
    \label{fig:physcache}
\end{figure*}

Figure~\ref{fig:physcache} illustrates the overall
architecture of the proposed framework.
PhysCache consists of three principal components:

\begin{itemize}

    \item A pretrained causal spatiotemporal Transformer
    that autoregressively predicts future physical fields
    using historical KV representations.

    \item A physics-aware token importance estimation
    mechanism that integrates physical diagnostics
    with accumulated attention relevance.

    \item A budget-constrained cache management policy
    that selectively retains informative historical
    representations without additional model training.

\end{itemize}

Unlike conventional physics-informed learning, which
primarily incorporates physical knowledge into model
training, PhysCache utilizes physical knowledge to
determine which historical representations should
remain accessible during inference.

This separation between model learning and cache
management enables the proposed framework to function
as an inference-time optimization mechanism for
compatible pretrained forecasting architectures.

\subsection{Comparison with Existing KV Cache Strategies}

Existing KV cache management methods can be broadly
categorized into full-cache retention, recency-based
eviction, attention-based selection, and numerical
compression.

Full KV caching preserves all historical representations
but introduces memory requirements that increase with
sequence length.

Sliding-window approaches reduce memory consumption by
retaining recent representations, potentially discarding
older information that remains relevant to future
predictions.

Attention-based approaches, including H2O
\cite{zhang2023h2o}, Scissorhands
\cite{liu2023scissorhands}, SnapKV
\cite{li2024snapkv}, and PyramidKV
\cite{cai2024pyramidkv}, exploit model-dependent
attention statistics to identify informative
historical tokens.

StreamingLLM \cite{xiao2024streamingllm} maintains
selected initial tokens together with recent
representations to support streaming inference.

Although several existing approaches operate without
additional training, their cache selection criteria
do not explicitly incorporate physical diagnostics
associated with the underlying dynamical system.

PhysCache complements these approaches by integrating
physical significance with attention-based relevance,
thereby introducing a domain-informed criterion for
inference-time memory allocation.

\begin{table*}[t]
\centering
\caption{
Conceptual comparison of representative KV cache
management strategies.
Attention-based selection refers to the explicit
use of attention statistics for cache retention.
Physics-aware selection denotes the explicit use
of physical diagnostics.
Training-free indicates that additional model
training is not required for cache management.
}
\label{tab:method_comparison}

\small
\setlength{\tabcolsep}{6pt}
\renewcommand{\arraystretch}{1.2}

\begin{tabular}{lccccc}
\toprule

\textbf{Method}
& \textbf{Training-Free}
& \textbf{Token Selection}
& \textbf{Attention-Based}
& \textbf{Recent Retention}
& \textbf{Physics-Aware} \\

\midrule

Full KV Cache
& \physcheck
& \physcross
& \physcross
& \physcross
& \physcross \\

Sliding Window
& \physcheck
& \physcheck
& \physcross
& \physcheck
& \physcross \\

H2O \cite{zhang2023h2o}
& \physcheck
& \physcheck
& \physcheck
& \physcheck
& \physcross \\

Scissorhands \cite{liu2023scissorhands}
& \physcheck
& \physcheck
& \physcheck
& \physcheck
& \physcross \\

StreamingLLM \cite{xiao2024streamingllm}
& \physcheck
& \physcheck
& \physcross
& \physcheck
& \physcross \\

SnapKV \cite{li2024snapkv}
& \physcheck
& \physcheck
& \physcheck
& \physcheck
& \physcross \\

PyramidKV \cite{cai2024pyramidkv}
& \physcheck
& \physcheck
& \physcheck
& \physcheck
& \physcross \\

\midrule

\textbf{PhysCache (Ours)}
& \physcheck
& \physcheck
& \physcheck
& \physcheck
& \physcheck \\

\bottomrule
\end{tabular}
\end{table*}

As summarized in Table~\ref{tab:method_comparison},
PhysCache distinguishes itself through the explicit
integration of physical diagnostics into training-free
cache selection.

Compared with full KV caching, PhysCache reduces
persistent KV storage and the number of historical
tokens involved in attention computation.

Compared with conventional compressed-cache strategies
operating under an identical memory budget, PhysCache
aims to preserve physically informative representations
that may not be identified solely through attention
statistics or token recency.

The resulting accuracy--efficiency advantage is
evaluated empirically rather than assumed from
the cache selection mechanism.

\subsection{Causal Spatiotemporal Forecaster}

Let $\mathcal{P}_p$ denote the $p$-th spatial patch,
with $N$ patches per physical field.
The current field is embedded as

\begin{equation}
\begin{aligned}
\mathbf{z}_{t,p}
={}& E_{\theta}
(\mathbf{X}_t|_{\mathcal{P}_p}) \\
&+\mathbf{e}^{\mathrm{space}}_p
+\mathbf{e}^{\mathrm{time}}_t,
\end{aligned}
\end{equation}

where $E_{\theta}$ denotes a patch encoder, and
$\mathbf{e}^{\mathrm{space}}_p$ and
$\mathbf{e}^{\mathrm{time}}_t$ represent spatial
and temporal positional embeddings, respectively.

A block-causal Transformer permits attention among
all patches within the current time step and
historical representations, while preventing
access to future physical fields.

At Transformer layer $\ell$ and attention head $h$,
each token $i=(s,p)$ produces

\begin{equation}
\begin{aligned}
\mathbf{k}^{\ell,h}_i
&=
\mathbf{W}^{\ell,h}_K
\mathbf{h}^{\ell}_i, \\
\mathbf{v}^{\ell,h}_i
&=
\mathbf{W}^{\ell,h}_V
\mathbf{h}^{\ell}_i.
\end{aligned}
\end{equation}

Let the current token indices be

\begin{equation}
\mathcal{I}_t
=
\{(t,p):p=1,\ldots,N\},
\end{equation}

and let $\mathcal{C}_{t-1}$ denote the retained
historical cache indices.

The candidate attention set is defined as

\begin{equation}
\mathcal{A}_t
=
\mathcal{C}_{t-1}
\cup
\mathcal{I}_t.
\end{equation}

Current queries attend to the candidate set through

\begin{equation}
\alpha_{q,i}^{\ell,h}(t)
=
\frac{
\exp(\xi_{q,i}^{\ell,h})
}{
\displaystyle
\sum_{j\in\mathcal{A}_t}
\exp(\xi_{q,j}^{\ell,h})
},
\end{equation}

where

\begin{equation}
\xi_{q,i}^{\ell,h}
=
\frac{
(\mathbf{q}^{\ell,h}_q)^\top
\mathbf{k}^{\ell,h}_i
}{
\sqrt{d_h}
},
\end{equation}

and $d_h$ denotes the attention head dimension.

The corresponding attention output is

\begin{equation}
\mathbf{o}_{q}^{\ell,h}(t)
=
\sum_{i\in\mathcal{A}_t}
\alpha_{q,i}^{\ell,h}(t)
\mathbf{v}^{\ell,h}_i.
\end{equation}

A decoder $D_{\psi}$ maps the final-layer
current patch representations $\mathbf{H}_t$
back to the physical grid:

\begin{equation}
\widehat{\mathbf{X}}_{t+1}
=
D_{\psi}(\mathbf{H}_t).
\end{equation}

The predicted field becomes the input at the
subsequent autoregressive step.

Only newly introduced patch representations are
processed, while retained historical keys and values
are reused with their original positional information.

The same retained token indices are shared across
Transformer layers, although their corresponding
key and value tensors remain layer-specific.

\subsection{Physics-Aware Cache Importance}

Conventional attention-based cache selection provides
a model-dependent estimate of token relevance.
However, attention magnitude alone does not explicitly
characterize the physical processes associated with
individual spatiotemporal representations.

PhysCache introduces complementary physical diagnostics
to estimate the dynamical significance of each token
when it enters the cache.

\paragraph{Local physical diagnostics.}

For a token $i=(s,p)$, we define temporal, spatial,
and governing-equation diagnostics:

\begin{align}
g_i^{\mathrm{temp}}
&=
\left\langle
\left\|
\frac{\mathbf{X}_s-\mathbf{X}_{s-1}}
{\Delta t}
\right\|_2
\right\rangle_{\mathcal{P}_p},
\\
g_i^{\mathrm{spat}}
&=
\left\langle
\|\nabla\mathbf{X}_s\|_F
\right\rangle_{\mathcal{P}_p},
\\
g_i^{\mathrm{pde}}
&=
\left\langle
|\mathcal{R}_s|
\right\rangle_{\mathcal{P}_p}.
\end{align}

Here, $\langle\cdot\rangle_{\mathcal{P}_p}$
denotes spatial averaging over the corresponding
patch.

Spatial derivatives are evaluated on the physical
grid before patch aggregation, respecting grid
spacing and boundary conditions.

For temporal and spatial diagnostics, each physical
channel is normalized using its training-set scale
before computing the corresponding norm.

The temporal diagnostic characterizes the local
rate of physical variation, while the spatial
diagnostic identifies heterogeneous structures
and sharp physical gradients.

The governing-equation diagnostic provides an
additional estimate of local dynamical activity
or departure from an approximate physical model.

\paragraph{Atmospheric dynamics.}

For atmospheric forecasting with temperature $T$
and horizontal wind $\mathbf{v}=[U,V]$, we define
an effective advection--diffusion diagnostic:

\begin{equation}
\begin{aligned}
\mathcal{R}_s
={}&
\frac{T_s-T_{s-1}}{\Delta t}
+\mathbf{v}_s\cdot\nabla T_s \\
&-\kappa\Delta T_s-Q_s,
\end{aligned}
\end{equation}

where $\kappa$ denotes an effective diffusivity
and $Q_s$ represents an externally available
forcing term, when specified.

When forcing information is unavailable, we set
$Q_s=0$ and interpret the resulting residual as
an approximate activity diagnostic rather than
an exact physical conservation law.

A large residual may indicate unresolved physical
processes, model error, or measurement noise in
addition to dynamical activity.
Consequently, its contribution can be disabled
when the underlying physical approximation is
unreliable.

All diagnostics are computed exclusively from
observed or predicted fields available at the
current inference step.

\paragraph{Calibrated physics score.}

For each diagnostic
$m\in\{\mathrm{temp},\mathrm{spat},\mathrm{pde}\}$,
we apply robust normalization using training-set
percentiles:

\begin{equation}
\widetilde{g}_i^m
=
\operatorname{clip}
\left(
\frac{g_i^m-q_{0.05}^m}
{q_{0.95}^m-q_{0.05}^m+\epsilon},
0,1
\right).
\end{equation}

Here, $q_{0.05}^m$ and $q_{0.95}^m$ denote
the fifth and ninety-fifth percentiles of
diagnostic $m$, respectively.

The physical importance score is defined as

\begin{equation}
\begin{aligned}
p_i
&=
\sum_m w_m\widetilde{g}_i^m, \\
w_m
&\geq 0,
\qquad
\sum_m w_m=1.
\end{aligned}
\end{equation}

Unavailable diagnostics, including temporal
quantities at the initial time, are omitted,
and the remaining weights are renormalized.

If no positively weighted diagnostic is
available, the physical score is set to zero.

The resulting physical importance score is
computed once when a token enters the cache
and subsequently stored as lightweight
cache metadata.

\subsection{Physics--Attention Utility Integration}

Physical activity alone does not necessarily
imply predictive relevance.
To account for model-dependent information,
PhysCache combines physical importance with
attention-based relevance.

Let $D$ and $A$ denote the number of Transformer
layers and attention heads, respectively.

The aggregated attention relevance of candidate
token $i$ is

\begin{equation}
u_i(t)
=
\frac{1}{DAN}
\sum_{\ell=1}^{D}
\sum_{h=1}^{A}
\sum_{q\in\mathcal{I}_t}
\alpha_{q,i}^{\ell,h}(t).
\end{equation}

We normalize the aggregated attention score as

\begin{equation}
\widetilde{u}_i(t)
=
\frac{
u_i(t)
}{
\displaystyle
\max_{j\in\mathcal{A}_t}u_j(t)
+\epsilon
}.
\end{equation}

To capture historical predictive relevance,
an exponential moving average is maintained:

\begin{equation}
\begin{aligned}
a_i(t)
={}&
\rho a_i(t-1) \\
&+
(1-\rho)\widetilde{u}_i(t),
\end{aligned}
\end{equation}

where $\rho\in[0,1)$ controls the decay
of historical attention relevance.

For newly introduced tokens, the attention
score is initialized as

\begin{equation}
a_i(t)=\widetilde{u}_i(t).
\end{equation}

The final physics-aware cache utility is
defined as

\begin{equation}
\boxed{
s_i(t)
=
\lambda p_i
+
(1-\lambda)a_i(t)
}
\label{eq:cache_utility}
\end{equation}

where $\lambda\in[0,1]$ determines the
relative contribution of physical importance
and attention relevance.

When $\lambda=0$, the proposed framework
reduces to an attention-only cache selection
policy with the same retention constraints.

When $\lambda=1$, cache utility is determined
exclusively by physical diagnostics, apart
from mandatory recent-token retention.

Intermediate values enable PhysCache to
integrate physical and representation-level
information without introducing additional
trainable parameters.

The diagnostic weights, attention decay,
and utility coefficients are calibrated
using validation data.

\subsection{Budget-Constrained KV Cache Management}

PhysCache formulates inference-time memory
management as a constrained token selection
problem.

To preserve short-range physical dynamics,
the $w$ most recent temporal blocks are
protected:

\begin{equation}
\begin{aligned}
\mathcal{M}_t
=
\{(s,p)\in\mathcal{A}_t:
t-w+1\leq s\leq t\}.
\end{aligned}
\end{equation}

The cache budget must satisfy

\begin{equation}
B\geq wN.
\end{equation}

After processing the current physical field,
the retained cache set is determined by

\begin{equation}
\mathcal{C}_t
=
\arg\max_{\substack{
\mathcal{M}_t\subseteq\mathcal{S}
\subseteq\mathcal{A}_t\\
|\mathcal{S}|\leq B
}}
\sum_{i\in\mathcal{S}}s_i(t).
\label{eq:cache_optimization}
\end{equation}

Because the utility scores are nonnegative
and the objective is additive, an optimal
solution to this modular selection problem
is obtained by retaining the mandatory
entries and selecting the highest-scoring
remaining candidates.

Specifically,

\begin{equation}
\begin{aligned}
\mathcal{C}_t
={}&
\mathcal{M}_t
\cup
\operatorname{TopK}
\big(
\mathcal{A}_t\setminus\mathcal{M}_t,\\
&\qquad
B-|\mathcal{M}_t|;
s(t)
\big).
\end{aligned}
\end{equation}

Here,
$\operatorname{TopK}(\mathcal{S},k;s)$
returns up to $k$ indices from $\mathcal{S}$
with the highest utility scores.

If fewer candidates are available than the
remaining cache capacity, all candidates
are retained.
Ties are resolved according to token recency.

The keys, values, positional information,
and utility metadata associated with
evicted tokens are discarded jointly.

The cache is initialized by processing
the observed historical sequence
chronologically using the same update rule.

During subsequent autoregressive forecasting,
the cache policy operates exclusively on
predicted physical fields and previously
retained representations.

No future ground-truth observations are
required for cache selection.

\subsection{Backbone Training and Training-Free Deployment}
\label{sec:training_free}

A central characteristic of PhysCache is the
explicit separation between forecasting model
training and inference-time cache management.

The forecasting backbone can be trained
independently using conventional supervised
learning or physics-informed objectives.

For the physics-informed backbone considered
in this study, the training objective is

\begin{equation}
\mathcal{L}_{\mathrm{train}}
=
\mathcal{L}_{\mathrm{data}}
+
\beta_s\mathcal{L}_{\mathrm{spat}}
+
\beta_r\mathcal{L}_{\mathrm{pde}},
\end{equation}

where $\beta_s$ and $\beta_r$ control the
contributions of spatial and governing-equation
regularization, respectively.

For a training rollout of length $K$,
the individual loss terms are

\begin{align}
\mathcal{L}_{\mathrm{data}}
&=
\frac{1}{K}
\sum_{k=1}^{K}
\|
\widehat{\mathbf{X}}_{t+k}
-
\mathbf{X}_{t+k}
\|_2^2,
\\
\mathcal{L}_{\mathrm{spat}}
&=
\frac{1}{K}
\sum_{k=1}^{K}
\|
\nabla\widehat{\mathbf{X}}_{t+k}
-
\nabla\mathbf{X}_{t+k}
\|_2^2,
\\
\mathcal{L}_{\mathrm{pde}}
&=
\frac{1}{K}
\sum_{k=1}^{K}
\|
\widehat{\mathcal{R}}_{t+k}
\|_2^2.
\end{align}

Here, $\widehat{\mathcal{R}}$ denotes
the physical residual evaluated on
consecutive predicted fields, starting
from the latest observed field.

When the governing equation is poorly
specified, $\beta_r$ may be set to zero.

Importantly, physics-informed backbone
training is not a prerequisite for
applying PhysCache.
The proposed cache policy can also be
applied to compatible forecasting models
trained exclusively with supervised
prediction objectives.

Let $\Theta^\star$ denote the complete
set of trained backbone parameters,
including the encoder, Transformer,
and decoder parameters.

After backbone training, PhysCache
maintains

\begin{equation}
\boxed{
\Theta_{\mathrm{PhysCache}}
=
\Theta_{\mathrm{Full}}
=
\Theta^\star
}
\label{eq:frozen_parameters}
\end{equation}

throughout inference.

No additional fine-tuning, parameter
updates, backpropagation, or gradient-based
optimization is performed to implement
the proposed cache selection policy.

Instead, inference-time adaptation is
restricted to the retained cache indices:

\begin{equation}
\mathcal{C}_t
=
\pi_{\mathrm{PhysCache}}
(
\mathcal{A}_t,
p,
a(t),
B
),
\end{equation}

where $\pi_{\mathrm{PhysCache}}$ denotes
the deterministic cache selection policy.

Physical diagnostic normalization and
cache-policy hyperparameters are calibrated
using training and validation data,
respectively.
Such calibration does not modify the
forecasting model parameters.

An identical frozen checkpoint is used
across all inference-time cache policies
to isolate the contribution of physics-aware
cache management from differences in
model training.

\subsection{Computational Complexity and Memory Efficiency}

Let $D$ denote the number of Transformer
layers, $N$ the number of spatial tokens
per temporal block, $d$ the total KV
dimension under standard multi-head
attention, and $b$ the number of bytes
per stored scalar.

After processing $T$ temporal blocks,
conventional full KV caching requires

\begin{equation}
M_{\mathrm{Full}}(T)
=
2DTNdb.
\label{eq:full_memory}
\end{equation}

The factor of two accounts for both
key and value tensors.

Consequently, persistent KV memory
increases linearly with the number
of processed temporal blocks.

Under a fixed cache budget $B$,
PhysCache bounds persistent KV storage by

\begin{equation}
\boxed{
M_{\mathrm{PhysCache}}(T)
\leq
2D\min(B,TN)db
}
\label{eq:physcache_memory}
\end{equation}

excluding positional information and
cache-score metadata.

Once the cache reaches its maximum
capacity, persistent KV storage remains
bounded independently of further increases
in the forecasting horizon.

\paragraph{Cache retention ratio.}

We define the nominal cache retention ratio
at temporal step $T$ as

\begin{equation}
r(T)
=
\min\left(1,\frac{B}{TN}\right).
\end{equation}

The corresponding nominal KV memory
reduction ratio is

\begin{equation}
\begin{aligned}
\eta_{\mathrm{KV}}(T)
&=
1-r(T) \\
&=
1-\min\left(1,\frac{B}{TN}\right).
\end{aligned}
\end{equation}

For example, retaining $25\%$ of the
full-cache token count corresponds to
a theoretical reduction of $75\%$ in
persistent key--value tensor storage.

This reduction does not directly represent
the reduction in total accelerator memory,
which additionally includes model parameters,
temporary activations, and cache-management
metadata.

\paragraph{Attention computation.}

For one autoregressive forecasting step,
full KV caching requires attention between
$N$ current queries and the accumulated
historical representations.

When $T$ previous temporal blocks are
retained, the corresponding attention
computation scales as

\begin{equation}
\mathcal{O}
\left(
DN(TN+N)d
\right).
\end{equation}

Under PhysCache, the corresponding
complexity is bounded by

\begin{equation}
\mathcal{O}
\left(
DN(B+N)d
\right).
\end{equation}

Therefore, for a fixed cache budget,
the attention computation associated
with historical representations no
longer increases indefinitely with
the forecasting horizon.

Before eviction, the current temporal
block temporarily introduces up to
$N$ additional tokens per layer.

\paragraph{Cache-management overhead.}

PhysCache introduces additional computation
for physical diagnostic evaluation,
attention-score aggregation, token ranking,
and cache reorganization.

For a fixed finite-difference stencil,
local physical diagnostics can be computed
with complexity approximately linear
in the number of physical grid elements:

\begin{equation}
\mathcal{O}(CHW).
\end{equation}

Physical scores are computed only when
new tokens enter the cache, avoiding
repeated physical diagnostic evaluation
for previously retained entries.

The cost of attention-score aggregation
depends on the underlying attention
implementation.
In particular, explicitly materializing
attention matrices may introduce additional
memory overhead compared with fused
attention kernels.

Consequently, theoretical KV storage
reductions and attention complexity
improvements must be distinguished from
empirically measured peak accelerator
memory and end-to-end inference latency.

\subsection{Attention Approximation Properties}

To characterize the local approximation
introduced by cache eviction, consider
a fixed query and its associated
key--value representations.

Let $\mathcal{E}$ denote the set of
evicted tokens and let

\begin{equation}
m
=
\sum_{i\in\mathcal{E}}\alpha_i
\end{equation}

represent their total normalized
attention mass.

Assume that the value representations
satisfy

\begin{equation}
\|\mathbf{v}_i\|_2
\leq
V_{\max}.
\end{equation}

Provided that some attention mass is
retained, the difference between the
full attention output $\mathbf{o}$
and the renormalized retained attention
output $\mathbf{o}_{\mathrm{ret}}$
satisfies

\begin{equation}
\boxed{
\|
\mathbf{o}
-
\mathbf{o}_{\mathrm{ret}}
\|_2
\leq
2V_{\max}m
}.
\label{eq:attention_error_bound}
\end{equation}

This result follows by expressing
the full attention output as a
convex combination of retained
and evicted value averages.

The bound motivates preserving tokens
with substantial attention relevance.

However, it does not guarantee that
local attention approximation errors
remain bounded throughout nonlinear,
multi-layer autoregressive forecasting.

Furthermore, the bound does not
establish that physically active
representations necessarily improve
predictive accuracy.

PhysCache introduces physical importance
as a complementary domain-informed
preference whose contribution must be
validated empirically under matched
cache budgets.

\subsection{Expected Advantages over Conventional KV Caching}

The proposed framework provides three
principal methodological advantages.

\paragraph{Training-free deployment.}

PhysCache operates on frozen pretrained
forecasting models without requiring
additional model training or parameter
modification.
This property separates inference-time
resource optimization from the original
model learning process.

\paragraph{Bounded inference-time memory.}

Compared with conventional full KV
caching, PhysCache constrains persistent
KV storage through a fixed token budget,
thereby enabling more scalable processing
of long historical sequences and
high-resolution physical fields.

\paragraph{Physics-aware information retention.}

Compared with conventional token eviction
strategies, PhysCache explicitly considers
the underlying physical dynamics associated
with historical representations.

The proposed integration of physical
diagnostics and attention relevance aims
to preserve dynamically informative
structures under constrained memory
budgets.

The central hypothesis is that, under
identical cache capacity, PhysCache
can achieve a more favorable trade-off
among forecasting accuracy, physical
consistency, and inference efficiency
than conventional cache selection
strategies.

This hypothesis is investigated through
controlled experiments using identical
forecasting checkpoints, matched memory
budgets, and consistent evaluation
protocols.

\section{Data and Experimental Setup}
\label{sec:experiments}

\subsection{Experimental Objectives}

The experimental evaluation is designed to investigate
whether physical knowledge provides an effective
inductive bias for training-free KV cache compression
in autoregressive spatiotemporal forecasting.

Beyond evaluating conventional accuracy--efficiency
trade-offs, we explicitly investigate whether
physical diagnostics capture the predictive
importance of historical representations that
may be overlooked by existing cache selection
strategies.

Specifically, we address the following research
questions:

\begin{itemize}

    \item \textbf{RQ1: Physical token importance.}
    Do physical diagnostics provide complementary
    information about the contribution of historical
    tokens to future forecasting accuracy?

    \item \textbf{RQ2: Accuracy under memory constraints.}
    Can PhysCache preserve forecasting accuracy
    more effectively than existing KV cache
    compression methods under identical memory
    budgets?

    \item \textbf{RQ3: Physical consistency.}
    Does physics-aware cache retention better
    preserve physically meaningful structures
    and dynamical evolution?

    \item \textbf{RQ4: Computational efficiency.}
    Can PhysCache reduce persistent KV storage,
    peak accelerator memory, and practical
    inference latency?

    \item \textbf{RQ5: Training-free generalization.}
    Can the proposed cache policy be applied
    across different pretrained forecasting
    architectures and physical systems without
    additional parameter optimization?

\end{itemize}

\subsection{Datasets}

We consider complementary scientific forecasting
benchmarks representing real-world atmospheric
dynamics and controlled physical systems.

\paragraph{WeatherBench 2.}

WeatherBench 2 provides global atmospheric fields
derived from the ERA5 reanalysis dataset
\cite{rasp2024weatherbench2,hersbach2020era5}.

We consider three physical variables:

\begin{equation}
    \mathbf{X}_t=[T_t,U_t,V_t],
\end{equation}

where $T_t$ denotes 2-m temperature, and $U_t$
and $V_t$ denote the horizontal components of
10-m wind.

Six-hourly atmospheric fields are aggregated
into daily averages to investigate extended-range
autoregressive forecasting.

Experiments are conducted at two target spatial
resolutions:

\begin{equation}
    H\times W
    \in
    \{32\times64,\;121\times240\}.
\end{equation}

The lower-resolution configuration enables
controlled methodological evaluation, whereas
the higher-resolution configuration investigates
the scalability of cache compression under
increasing spatial token counts.

The dataset is chronologically partitioned into
training (1979--2017), validation (2018--2019),
and test (2020--2023) periods.

All normalization statistics are computed
exclusively from the training period.
Cache-policy hyperparameters are selected using
validation data without accessing test observations.

Given 90 days of historical observations,
the forecasting model autoregressively predicts
future atmospheric fields over horizons of

\begin{equation}
    K\in\{1,5,10,15,30\}\;\mathrm{days}.
\end{equation}

Because the selected variables, temporal aggregation,
and forecasting protocol differ from the standard
WeatherBench 2 evaluation, this configuration is
treated as a WeatherBench 2-derived forecasting
task rather than a direct comparison with its
official leaderboard.

\paragraph{PDEBench.}

To investigate generalization beyond atmospheric
forecasting, we consider PDEBench
\cite{takamoto2022pdebench}, which provides
numerically simulated trajectories governed by
specified partial differential equations.

Our primary controlled benchmark consists of
two-dimensional reaction--diffusion systems.

For a generic reaction--diffusion equation,

\begin{equation}
    \frac{\partial u}{\partial t}
    =
    D_u\Delta u+F(u,v),
\end{equation}

the corresponding physical residual is

\begin{equation}
\begin{aligned}
    \mathcal{R}^{u}_s
    ={}&
    \frac{u_s-u_{s-1}}{\Delta t}
    -D_u\Delta u_s\\
    &-F(u_s,v_s),
\end{aligned}
\end{equation}

where $D_u$ denotes the diffusion coefficient
and $F$ represents the reaction term.

An analogous residual is defined for the
remaining physical variables.

To evaluate generalization across distinct
dynamical regimes, additional experiments
are planned on advection-dominated or
compressible fluid dynamics systems, subject
to dataset availability and computational
resources.

Independent simulation trajectories are used
for training, validation, and testing to prevent
information leakage.

The temporal context length, rollout horizon,
and physical diagnostics are specified according
to the characteristics of each physical system.

\subsection{Forecasting Backbones}

To isolate the contribution of inference-time
cache management, all cache policies are
evaluated using identical pretrained
forecasting checkpoints within each
experimental configuration.

The primary backbone is the block-causal
spatiotemporal Transformer introduced in
Section~\ref{sec:methodology}.

We consider two independent training objectives:

\begin{itemize}

    \item \textbf{Data-driven backbone:}
    A forecasting Transformer trained exclusively
    using supervised prediction objectives.

    \item \textbf{Physics-informed backbone:}
    An otherwise identical Transformer trained
    using supervised prediction objectives
    together with spatial and governing-equation
    regularization.

\end{itemize}

To investigate architectural generalization,
we additionally consider a factorized
spatiotemporal Transformer that separates
spatial attention from causal temporal attention.

For the factorized architecture, PhysCache
is applied to the historical KV representations
of the causal temporal attention modules.

All forecasting backbones are trained
independently of cache compression.

After training, their parameters remain
frozen throughout cache-policy evaluation:

\begin{equation}
    \Theta_{\mathrm{PhysCache}}
    =
    \Theta_{\mathrm{Full}}
    =
    \Theta^\star.
\end{equation}

PhysCache introduces no additional trainable
parameters and requires no fine-tuning or
gradient-based optimization.

Diagnostic calibration and cache-policy
hyperparameter selection are performed
separately from backbone training.

This experimental design distinguishes
architecture-level generalization from
generalization across different training
objectives.

\subsection{Baseline Methods}

We compare PhysCache against representative
KV cache management strategies covering
full retention, recency-based eviction,
attention-based selection, and training-free
cache compression.

\paragraph{Full KV Cache.}

All historical key--value representations
are retained throughout autoregressive
forecasting.

This configuration serves as the uncompressed
reference for forecasting accuracy, memory
consumption, and inference latency.

\paragraph{Sliding Window.}

Only the most recent historical representations
are retained under a fixed cache budget.

This baseline evaluates whether physically
informed retention provides benefits beyond
temporal locality.

\paragraph{Random Eviction.}

Historical cache entries are randomly removed
subject to mandatory recent-token protection.

This baseline evaluates the importance of
structured token selection.

\paragraph{H2O.}

H2O \cite{zhang2023h2o} retains historical
representations according to accumulated
attention importance while preserving
recent entries.

\paragraph{Scissorhands.}

Scissorhands \cite{liu2023scissorhands}
exploits the persistence of token importance
across autoregressive inference steps.

\paragraph{StreamingLLM.}

StreamingLLM \cite{xiao2024streamingllm}
preserves selected initial tokens together
with recent historical representations.

\paragraph{SnapKV.}

SnapKV \cite{li2024snapkv} identifies important
historical representations using attention
patterns derived from an observation window.

\paragraph{PyramidKV.}

PyramidKV \cite{cai2024pyramidkv} employs
layer-dependent cache allocation according
to the hierarchical attention characteristics
of Transformer models.

\paragraph{Matched Attention-Only Cache.}

To isolate the contribution of physical
diagnostics, we evaluate an attention-only
variant of PhysCache by setting

\begin{equation}
    \lambda=0.
\end{equation}

This variant uses the same attention aggregation,
recent-token protection, cache budget, and
eviction schedule as PhysCache.

\paragraph{Physics-Only Cache.}

We evaluate a physics-only variant by setting

\begin{equation}
    \lambda=1.
\end{equation}

This configuration investigates the predictive
value of physical diagnostics independently
of attention relevance.

\paragraph{Shuffled Physics Cache.}

To determine whether improvements originate
from meaningful physical information rather
than the introduction of an additional
ranking signal, we randomly permute physical
importance scores among eligible historical
tokens:

\begin{equation}
    p_i^{\mathrm{shuffle}}
    =
    p_{\pi(i)},
\end{equation}

where $\pi$ denotes a random permutation.

The resulting cache utility is

\begin{equation}
    s_i^{\mathrm{shuffle}}(t)
    =
    \lambda p_i^{\mathrm{shuffle}}
    +(1-\lambda)a_i(t).
\end{equation}

This control preserves the marginal distribution
of physical importance scores while disrupting
their association with the corresponding
physical representations.

\paragraph{PhysCache (Ours).}

PhysCache integrates physical importance
and attention relevance under a constrained
inference-time memory budget.

All forecasting parameters remain frozen,
and no additional model training is performed.

\subsection{Baseline Adaptation and Fair Comparison}

Existing KV cache compression methods are
primarily developed for autoregressive
language models.

Their application to scientific forecasting
requires adaptation to continuous physical
fields and block-causal spatiotemporal
attention.

We preserve the defining cache selection
principles of each baseline while adapting
token indexing, observation windows, and
eviction schedules to the forecasting
architecture.

Within each experimental configuration,
all methods use identical:

\begin{itemize}

    \item Pretrained forecasting checkpoints;
    \item Input sequences and forecasting horizons;
    \item Physical variables and spatial resolutions;
    \item Numerical precision and batch sizes;
    \item Hardware and software environments.

\end{itemize}

All compressed-cache methods are compared
under matched persistent KV memory budgets.

For layer-dependent or head-dependent methods,
the aggregate number of stored key--value
elements is matched rather than imposing
identical token capacities across individual
layers or attention heads.

The uncompressed full-cache configuration
is evaluated separately as a reference.

Baseline-specific hyperparameters are selected
using the same validation data and comparable
hyperparameter search budgets.

All adaptations and departures from the
original cache management algorithms are
explicitly documented.

\subsection{Cache Budget and Compression Settings}

We investigate cache retention ratios of

\begin{equation}
    r\in\{0.10,0.25,0.50,0.75,1.00\}.
\end{equation}

Let $N_{\mathrm{full}}$ denote the maximum
number of historical tokens retained per
layer by the uncompressed model over a
complete forecasting rollout.

For uniform per-layer cache allocation,
the cache budget is defined as

\begin{equation}
    B=\lfloor rN_{\mathrm{full}}\rfloor.
\end{equation}

The budget remains fixed throughout each
forecasting rollout.

For PhysCache, the protected recent window
satisfies

\begin{equation}
    B\geq wN,
\end{equation}

where $w$ denotes the number of protected
temporal blocks and $N$ denotes the number
of spatial tokens per block.

For layer-dependent and head-dependent
compression methods, the total persistent
KV memory is matched to the corresponding
uniform-budget configuration.

The nominal compression ratio is

\begin{equation}
    \eta_{\mathrm{KV}}=1-r.
\end{equation}

Cache retention ratios of $25\%$ and $50\%$
therefore correspond to nominal persistent
KV storage reductions of $75\%$ and $50\%$,
respectively, at the maximum reference
sequence length.

Actual cache occupancy is recorded throughout
the forecasting rollout to distinguish
nominal compression ratios from realized
memory savings.

\subsection{Validation of Physical Token Importance}
\label{sec:importance_validation}

A central hypothesis of PhysCache is that
physical diagnostics provide complementary
information about the predictive importance
of historical representations.

To investigate this hypothesis independently
of aggregate forecasting performance,
we introduce a counterfactual token importance
analysis.

\subsubsection{Oracle-Based Token Importance}

Let $\mathcal{C}_t$ denote a reference cache
at forecasting step $t$.

Given a frozen forecasting model and an
evaluation horizon $h$, we define the
forecasting loss associated with a cache
configuration as

\begin{equation}
\begin{aligned}
    \mathcal{L}_{t,h}(\mathcal{C}_t)
    =
    \frac{1}{h}
    \sum_{k=1}^{h}
    \ell\left(
        \widehat{\mathbf{X}}_{t+k}
        (\mathcal{C}_t),
        \mathbf{X}_{t+k}
    \right),
\end{aligned}
\end{equation}

where $\ell$ denotes a normalized forecasting
error.

For a historical token $i$, its counterfactual
predictive importance is defined as

\begin{equation}
\begin{aligned}
    I_i^{\mathrm{oracle}}(t,h)
    ={}&
    \mathcal{L}_{t,h}
    (\mathcal{C}_t\setminus\{i\})\\
    &-
    \mathcal{L}_{t,h}(\mathcal{C}_t).
\end{aligned}
\label{eq:oracle_importance}
\end{equation}

The corresponding key and value representations
are removed consistently across the relevant
Transformer layers.

All other cached representations, positional
information, and model parameters remain
unchanged.

Both counterfactual rollouts use identical
subsequent cache update rules.

A positive oracle importance indicates that
removing the corresponding token increases
future forecasting error.

Conversely, a negative value indicates that
removing the token improves forecasting
performance in the evaluated context.

Because individual token contributions may
depend on interactions with other cached
representations, this measure is interpreted
as a conditional marginal contribution
rather than an absolute measure of importance.

To maintain computational feasibility,
oracle importance is estimated on a
stratified subset of historical tokens,
covering different temporal positions,
spatial locations, physical importance
levels, and attention relevance levels.

\subsubsection{Importance Ranking Agreement}

We compare the predictive importance
estimated by the following scoring functions:

\begin{equation}
\begin{aligned}
    S_i^{\mathrm{attn}}(t)
    &=a_i(t),\\
    S_i^{\mathrm{phys}}(t)
    &=p_i,\\
    S_i^{\mathrm{joint}}(t)
    &=\lambda p_i+(1-\lambda)a_i(t).
\end{aligned}
\end{equation}

The agreement between each estimated
importance score and oracle importance
is quantified using Spearman rank
correlation:

\begin{equation}
    \rho_{\mathrm{rank}}^{(m)}
    =
    \operatorname{Spearman}
    \left(
        S^{(m)},
        I^{\mathrm{oracle}}
    \right),
\end{equation}

where

\begin{equation}
    m\in
    \{\mathrm{attn},\mathrm{phys},\mathrm{joint}\}.
\end{equation}

We additionally evaluate Kendall rank
correlation and top-$k$ importance
retrieval accuracy.

Let $\mathcal{T}_k^{(m)}$ and
$\mathcal{T}_k^{\mathrm{oracle}}$ denote
the sets of $k$ highest-ranked tokens
according to the estimated and oracle
importance scores, respectively.

The top-$k$ retrieval score is

\begin{equation}
    P@k^{(m)}
    =
    \frac{
        |\mathcal{T}_k^{(m)}
        \cap
        \mathcal{T}_k^{\mathrm{oracle}}|
    }{k}.
\end{equation}

These metrics evaluate whether physics-aware
utility provides a more informative ranking
of historical representations than attention
relevance alone.

\subsubsection{Physics--Attention Disagreement Analysis}

To investigate when physical information
provides complementary predictive value,
we partition historical tokens according
to their physical importance and attention
relevance.

Using thresholds determined from validation
data, tokens are assigned to four groups:

\begin{equation}
\begin{aligned}
    \mathcal{G}_{HH}
    &=
    \{i:p_i\geq\tau_p,\;
          a_i(t)\geq\tau_a\},\\
    \mathcal{G}_{HL}
    &=
    \{i:p_i\geq\tau_p,\;
          a_i(t)<\tau_a\},\\
    \mathcal{G}_{LH}
    &=
    \{i:p_i<\tau_p,\;
          a_i(t)\geq\tau_a\},\\
    \mathcal{G}_{LL}
    &=
    \{i:p_i<\tau_p,\;
          a_i(t)<\tau_a\}.
\end{aligned}
\end{equation}

Particular attention is given to
$\mathcal{G}_{HL}$, representing tokens
with high physical importance but low
attention relevance.

For each group, we compute the mean
counterfactual predictive importance:

\begin{equation}
    \overline{I}_{\mathcal{G}}
    =
    \frac{1}{|\mathcal{G}|}
    \sum_{i\in\mathcal{G}}
    I_i^{\mathrm{oracle}}.
\end{equation}

Comparisons between groups additionally
control for token age and attention
relevance where possible.

This analysis investigates whether
physically informative representations
can contribute to future forecasting
despite receiving relatively low
attention scores.

\subsubsection{Horizon-Dependent Importance}

Physical relevance may depend on the
forecasting horizon.

We therefore evaluate oracle importance
across multiple future horizons:

\begin{equation}
    h\in\{1,5,10,15,30\},
\end{equation}

where applicable to the temporal
resolution of the dataset.

This analysis investigates whether
physical diagnostics become increasingly
informative for longer-horizon forecasting,
where the consequences of removing
dynamically relevant historical information
may accumulate over time.

\subsubsection{Structured Token Removal}

Individual token removal may underestimate
the importance of spatially correlated
representations.

We additionally evaluate the removal of
spatially contiguous token groups and
complete historical temporal blocks.

For a group of historical tokens
$\mathcal{S}\subseteq\mathcal{C}_t$,
group-level oracle importance is defined as

\begin{equation}
\begin{aligned}
    I_{\mathcal{S}}^{\mathrm{oracle}}
    ={}&
    \mathcal{L}_{t,h}
    (\mathcal{C}_t\setminus\mathcal{S})\\
    &-
    \mathcal{L}_{t,h}(\mathcal{C}_t).
\end{aligned}
\end{equation}

Groups are compared under matched removal
sizes to account for differences in the
number of evicted representations.

This analysis evaluates whether physical
diagnostics capture the importance of
coherent dynamical structures beyond
individual token-level contributions.

Importantly, future ground-truth observations
are used exclusively for offline importance
analysis.

Oracle importance is never used for
inference-time cache selection, model
optimization, or test-time hyperparameter
selection.

\subsection{Evaluation Metrics}

\paragraph{Forecasting accuracy.}

Forecasting performance is evaluated using
Root Mean Squared Error (RMSE), Mean
Absolute Error (MAE), and normalized RMSE.

For atmospheric fields, area-weighted errors
are computed to account for latitude-dependent
grid-cell areas.

Errors are reported separately for each
physical variable and forecasting horizon.

The relative forecasting degradation
with respect to full KV caching is

\begin{equation}
\begin{aligned}
    \Delta_{\mathrm{RMSE}}
    =
    \frac{
        \mathrm{RMSE}_{\mathrm{method}}
        -
        \mathrm{RMSE}_{\mathrm{full}}
    }{
        \mathrm{RMSE}_{\mathrm{full}}
    }
    \times100\%.
\end{aligned}
\end{equation}

\paragraph{Physical consistency.}

Physical consistency is evaluated using
spatial gradient errors and governing-equation
residuals:

\begin{equation}
    E_{\mathrm{grad}}
    =
    \frac{1}{K}
    \sum_{k=1}^{K}
    \left\|
        \nabla\widehat{\mathbf{X}}_{t+k}
        -
        \nabla\mathbf{X}_{t+k}
    \right\|_2^2,
\end{equation}

and

\begin{equation}
    E_{\mathrm{pde}}
    =
    \frac{1}{K}
    \sum_{k=1}^{K}
    \left\|
        \widehat{\mathcal{R}}_{t+k}
    \right\|_2^2.
\end{equation}

Residual-based evaluation is supplemented
with physical quantities that are not
directly used in cache utility estimation.

Depending on the physical system, these
include spectral energy errors, spatial
correlation statistics, extreme-event
forecasting errors, and applicable
conservation-law violations.

For atmospheric forecasting, approximate
governing-equation residuals are interpreted
as diagnostic measures rather than exact
conservation errors.

\paragraph{Physical token importance.}

The effectiveness of token importance
estimation is evaluated using Spearman
rank correlation, Kendall rank correlation,
and top-$k$ retrieval accuracy relative
to counterfactual oracle importance.

\paragraph{Persistent KV memory.}

We measure the actual number of bytes
occupied by retained key--value tensors
throughout inference.

The relative persistent KV memory reduction
is defined as

\begin{equation}
    \eta_{\mathrm{mem}}
    =
    \left(
        1-
        \frac{
            M_{\mathrm{method}}
        }{
            M_{\mathrm{full}}
        }
    \right)
    \times100\%.
\end{equation}

\paragraph{Peak accelerator memory.}

Peak accelerator memory includes model
parameters, temporary activations,
attention computation, KV tensors,
and cache-management metadata.

This metric distinguishes practical
memory savings from theoretical
KV storage reductions.

\paragraph{Inference latency.}

We separately measure historical context
processing latency, mean autoregressive
step latency, and end-to-end forecasting
latency.

The inference speedup relative to full
KV caching is defined as

\begin{equation}
    S_{\mathrm{latency}}
    =
    \frac{
        \tau_{\mathrm{full}}
    }{
        \tau_{\mathrm{method}}
    }.
\end{equation}

\paragraph{Forecasting throughput.}

Forecasting throughput is measured as

\begin{equation}
    \mathrm{Throughput}
    =
    \frac{K}{\tau_{\mathrm{rollout}}},
\end{equation}

representing the number of predicted
physical fields generated per second
for a single forecasting sequence.

We additionally report predicted spatial
tokens per second when comparing different
spatial resolutions.

\paragraph{Training-free deployment cost.}

We report additional trainable parameters,
additional optimization steps, diagnostic
calibration cost, and hyperparameter
selection cost.

PhysCache requires no additional
gradient-based model optimization.

However, diagnostic calibration and
validation-based hyperparameter selection
remain necessary and are reported separately.

\subsection{Efficiency Measurement Protocol}

All computational measurements are conducted
under consistent hardware, software,
numerical precision, and batch-size
configurations.

Warm-up iterations and accelerator
synchronization are applied before
recording inference latency.

Efficiency measurements include the
complete overhead associated with:

\begin{itemize}

    \item Physical diagnostic computation;
    \item Attention-score aggregation;
    \item Cache utility estimation;
    \item Token ranking and selection;
    \item Cache eviction and memory reorganization.

\end{itemize}

Particular attention is given to the cost
of extracting attention statistics from
memory-efficient attention implementations.

We distinguish controlled comparisons
using identical attention implementations
from practical deployment comparisons
using optimized implementations of each
cache management strategy.

Any additional memory consumption arising
from explicit attention matrix materialization
is included in the reported peak accelerator
memory.

Computational measurements are repeated
across multiple runs, with mean latency
and runtime variability reported.

The offline oracle importance analysis
is excluded from deployment latency because
it is not part of the PhysCache inference
algorithm.

\subsection{Ablation Studies}

We conduct systematic ablation studies
to identify the individual contributions
of PhysCache.

\paragraph{Physical diagnostic ablation.}

Temporal variation, spatial gradients,
and governing-equation residuals are
independently removed from the physical
importance score.

The remaining diagnostic weights are
renormalized.

\paragraph{Physics--attention integration.}

We investigate the relative contribution
of physical importance by varying

\begin{equation}
    \lambda
    \in
    \{0,0.25,0.50,0.75,1.00\}.
\end{equation}

The endpoints correspond to the matched
attention-only and physics-only policies.

\paragraph{Physical information validity.}

The original physical importance scores
are compared against shuffled physical
scores under otherwise identical cache
selection configurations.

This experiment evaluates whether
improvements originate from the physical
association between diagnostic scores
and historical representations.

\paragraph{Recent-token protection.}

We investigate the influence of the
protected temporal window by varying
$w$ under feasible cache capacity
constraints.

\paragraph{Attention accumulation.}

The contribution of historical attention
relevance is evaluated by varying the
exponential moving average coefficient
$\rho$.

\paragraph{Physical score normalization.}

We investigate the sensitivity of cache
selection to diagnostic normalization
and percentile calibration.

\paragraph{Backbone training.}

PhysCache is evaluated on both data-driven
and physics-informed forecasting backbones.

This experiment determines whether
physics-aware cache selection provides
complementary benefits independently
of physics-informed model training.

\paragraph{Architecture generalization.}

We compare PhysCache across block-causal
and factorized spatiotemporal Transformers.

This analysis evaluates whether the
proposed cache management principle
generalizes beyond a single attention
architecture.

\paragraph{Cache-management overhead.}

The computational costs of physical
diagnostics, attention aggregation,
and token selection are measured separately.

This analysis identifies configurations
in which cache-management overhead may
offset theoretical attention computation
savings.

\subsection{Scalability and Generalization Analysis}

To characterize the scalability of
PhysCache, we investigate performance
under increasing historical context
lengths, forecasting horizons, spatial
resolutions, and Transformer depths.

We evaluate both fixed absolute memory
budgets and fixed relative cache
retention ratios.

The former investigates bounded-memory
forecasting as the sequence length
increases, whereas the latter enables
controlled comparisons across different
compression levels.

Generalization is evaluated across
distinct physical systems, forecasting
architectures, and backbone training
objectives.

System-specific physical diagnostics
may be adapted to the corresponding
governing equations, while the underlying
cache utility and budget-constrained
selection mechanisms remain unchanged.

Where physical diagnostics are comparable,
we additionally investigate whether
cache-policy hyperparameters calibrated
in one configuration can be transferred
to another without further tuning.

No additional backbone training is
performed when introducing PhysCache
to an already trained compatible
forecasting model.

\subsection{Statistical Analysis}

Forecasting performance is evaluated
across multiple independent training
seeds and test forecasting sequences.

All cache policies are compared using
paired evaluations on identical test
inputs and frozen forecasting checkpoints.

For atmospheric forecasting, uncertainty
estimation accounts for temporal
dependence among overlapping forecasting
windows.

For PDEBench, independent simulation
trajectories are treated as the primary
statistical evaluation units.

We report mean performance, variability,
and $95\%$ confidence intervals using
paired bootstrap procedures with
appropriate temporal or trajectory-level
resampling.

Statistical comparisons focus on
forecasting accuracy, physical consistency,
and token importance ranking agreement
under matched cache budgets.

Where multiple statistical comparisons
are performed, appropriate corrections
are applied to control the corresponding
error rates.

\subsection{Accuracy--Efficiency Pareto Analysis}

The overall objective of PhysCache is
to improve the trade-off between
forecasting performance and inference-time
computational cost.

For each cache configuration, we define
the evaluation vector

\begin{equation}
\begin{aligned}
    \mathbf{J}
    =
    \big[
        E_{\mathrm{forecast}},
        E_{\mathrm{physics}},
        M_{\mathrm{peak}},
        \tau_{\mathrm{inference}}
    \big],
\end{aligned}
\end{equation}

where the individual components represent
forecasting error, physical inconsistency,
peak accelerator memory, and inference
latency.

A cache configuration is Pareto-efficient
when no alternative configuration improves
at least one objective without worsening
another objective.

We compare the Pareto frontiers obtained
by PhysCache and existing cache compression
methods across different memory budgets.

In addition to memory-matched comparisons,
we investigate accuracy-matched memory
savings and latency-matched forecasting
performance.

The primary criterion for evaluating
PhysCache is whether physics-aware cache
selection introduces favorable operating
points that cannot be achieved through
conventional attention-based or
recency-based cache management alone.

\section{Expected Results}
\label{sec:expected_results}

The central hypothesis of PhysCache is that physical
knowledge provides complementary information about
the predictive importance of historical representations,
thereby enabling more effective training-free KV cache
compression in spatiotemporal forecasting.

Rather than solely reducing cache memory consumption,
PhysCache aims to improve the accuracy--efficiency
trade-off by preserving dynamically informative
representations that may be overlooked by conventional
cache management strategies.

The following outcomes represent research hypotheses,
theoretical expectations, and experimental targets
rather than measured empirical results.

\subsection{Validation of Physical Token Importance}

The primary expected outcome is that physical
diagnostics provide complementary information about
the predictive importance of historical tokens
beyond conventional attention-based relevance.

As described in
Section~\ref{sec:importance_validation},
counterfactual oracle importance quantifies the
change in future forecasting error resulting
from the removal of individual historical tokens.

We hypothesize that the joint physics--attention
utility provides a more informative approximation
of oracle importance than either physical
diagnostics or attention relevance alone.

Specifically, the expected ranking relationship is

\begin{equation}
\begin{aligned}
    \rho_{\mathrm{rank}}^{\mathrm{joint}}
    &>
    \rho_{\mathrm{rank}}^{\mathrm{attn}},\\
    \rho_{\mathrm{rank}}^{\mathrm{joint}}
    &>
    \rho_{\mathrm{rank}}^{\mathrm{phys}}.
\end{aligned}
\end{equation}

Similarly, the joint utility is expected to
improve the retrieval of tokens with high
counterfactual predictive importance:

\begin{equation}
    P@k^{\mathrm{joint}}
    >
    P@k^{\mathrm{attn}}.
\end{equation}

Consistent improvements in Spearman correlation,
Kendall correlation, and top-$k$ retrieval accuracy
would support the hypothesis that physical
diagnostics provide information not fully
captured by attention statistics.

Such findings would establish an empirical
foundation for physics-aware cache selection
beyond the performance of the proposed
compression algorithm itself.

\subsection{Physics--Attention Disagreement}

A particularly important expected finding
concerns historical tokens exhibiting high
physical importance but relatively low
attention relevance.

Conventional attention-based eviction strategies
may assign low retention priority to such
representations despite their potential
contribution to subsequent physical evolution.

We hypothesize that tokens belonging to the
high-physics, low-attention group
$\mathcal{G}_{HL}$ exhibit greater counterfactual
predictive importance than tokens belonging
to the low-physics, low-attention group
$\mathcal{G}_{LL}$:

\begin{equation}
    \overline{I}_{\mathcal{G}_{HL}}
    >
    \overline{I}_{\mathcal{G}_{LL}}.
\end{equation}

This comparison is particularly informative
when token age and attention relevance
are controlled.

If supported empirically, this relationship
would indicate that attention relevance alone
may be insufficient to characterize the
predictive significance of historical
representations in physical dynamical systems.

Furthermore, we expect that the complementary
value of physical diagnostics may become
more pronounced over longer forecasting
horizons, where the consequences of removing
dynamically informative representations
can accumulate through autoregressive
prediction.

However, high physical activity does not
necessarily imply high predictive importance.
The disagreement analysis therefore evaluates
the conditions under which physical information
provides meaningful additional guidance
for cache retention.

\subsection{Validity of Physical Information}

The shuffled physics control is expected
to distinguish the contribution of meaningful
physical information from the effect of
introducing an additional ranking signal.

Although the shuffled control preserves
the marginal distribution of physical
importance scores, it disrupts their
association with the corresponding
spatiotemporal representations.

Under identical cache budgets and forecasting
checkpoints, we hypothesize that

\begin{equation}
\begin{aligned}
    \mathrm{RMSE}_{\mathrm{PhysCache}}
    <
    \mathrm{RMSE}_{\mathrm{Shuffle}}.
\end{aligned}
\end{equation}

We further expect the original physics-aware
utility to exhibit stronger agreement with
counterfactual oracle importance than its
shuffled counterpart:

\begin{equation}
    \rho_{\mathrm{rank}}^{\mathrm{joint}}
    >
    \rho_{\mathrm{rank}}^{\mathrm{shuffle}}.
\end{equation}

These comparisons are intended to establish
whether improvements arise from the meaningful
association between physical diagnostics and
historical representations rather than from
arbitrary perturbations of attention-based
importance rankings.

If the shuffled control achieves comparable
performance, the proposed interpretation of
physical importance would require further
investigation.

\subsection{Forecasting Accuracy under Matched Cache Budgets}

The principal expected advantage of PhysCache
over existing KV cache compression methods
is improved forecasting accuracy under
identical persistent memory budgets.

Recency-based strategies may discard older
representations that remain relevant to
future physical evolution, whereas
attention-based strategies may overlook
physically informative tokens with relatively
low attention relevance.

By integrating physical and representation-level
information, PhysCache is expected to retain
a more informative subset of historical
representations.

For a fixed cache budget $B$, the central
forecasting hypothesis is

\begin{equation}
\begin{aligned}
    \mathrm{RMSE}_{\mathrm{PhysCache}}(B)
    <
    \mathrm{RMSE}_{\mathrm{Attention}}(B),
\end{aligned}
\end{equation}

where the matched attention-only baseline
uses the same forecasting checkpoint,
attention aggregation mechanism, recent-token
protection, and eviction schedule.

We additionally investigate whether this
advantage extends to representative
training-free KV cache compression methods,
including H2O, Scissorhands, StreamingLLM,
SnapKV, and PyramidKV.

A practical experimental target is to achieve
a $50\%$--$75\%$ reduction in persistent
KV storage while maintaining forecasting
accuracy close to the full-cache reference.

For example, a relative RMSE degradation
below $5\%$ at these compression levels
would represent a potentially meaningful
accuracy--memory trade-off.

These numerical thresholds are illustrative
research targets rather than established
performance guarantees.

The strongest evidence for the proposed
framework would be consistent improvements
over existing compression methods across
multiple physical systems, forecasting
horizons, and memory budgets.

\subsection{Preservation of Physical Consistency}

Beyond conventional forecasting accuracy,
PhysCache is expected to better preserve
physically meaningful structures under
constrained memory budgets.

For atmospheric forecasting, such structures
may include localized temperature gradients,
rapidly evolving wind patterns, and
transport-related phenomena.

For reaction--diffusion systems, dynamically
informative representations may correspond
to evolving reaction fronts, concentration
gradients, and spatially coupled processes.

Under matched cache budgets, we hypothesize

\begin{equation}
\begin{aligned}
    E_{\mathrm{grad}}^{\mathrm{PhysCache}}
    &<
    E_{\mathrm{grad}}^{\mathrm{Attention}},\\
    E_{\mathrm{pde}}^{\mathrm{PhysCache}}
    &<
    E_{\mathrm{pde}}^{\mathrm{Attention}}.
\end{aligned}
\end{equation}

However, because some physical diagnostics
are directly incorporated into cache utility
estimation, improvements in these metrics
alone may provide insufficient evidence
of broader physical consistency.

Accordingly, improvements are also expected
to be reflected in independent physical
evaluation metrics, including spectral
energy errors, spatial correlation
statistics, extreme-event forecasting
errors, and applicable conservation-law
violations.

The agreement between conventional
forecasting metrics and independent
physical metrics would strengthen the
interpretation that PhysCache preserves
dynamically meaningful information rather
than merely favoring its predefined
physical diagnostics.

\subsection{Persistent KV Memory Reduction}

Compared with conventional full KV caching,
PhysCache provides bounded persistent
key--value tensor storage through
budget-constrained token retention.

After processing $T$ temporal blocks
with $N$ spatial tokens per block,
the nominal persistent KV memory
reduction is

\begin{equation}
    \eta_{\mathrm{KV}}(T)
    =
    1-
    \min\left(1,\frac{B}{TN}\right).
\end{equation}

Consequently, retaining $25\%$ or $50\%$
of the maximum full-cache capacity
corresponds to theoretical persistent
KV storage reductions of $75\%$ or
$50\%$, respectively, at the maximum
reference sequence length.

Unlike conventional full KV caching,
whose persistent storage increases
with sequence length, PhysCache maintains
bounded KV storage after reaching
the predefined cache capacity.

The practical memory benefits are
expected to become increasingly relevant
for long historical contexts,
high-resolution physical fields,
and extended autoregressive rollouts.

Nevertheless, equivalent cache budgets
also provide comparable nominal KV
storage reductions for other token
eviction methods.

Therefore, memory reduction alone
does not establish the superiority
of PhysCache.

Its distinctive advantage must instead
be demonstrated through improved
forecasting performance or physical
consistency at comparable memory costs.

\subsection{Inference Latency and Throughput}

By reducing the number of retained
historical representations, PhysCache
reduces the attention computation
associated with long-context
autoregressive forecasting.

For a fixed cache budget, the attention
complexity is bounded by

\begin{equation}
    \mathcal{O}
    \left(
        DN(B+N)d
    \right),
\end{equation}

whereas conventional full KV caching
requires

\begin{equation}
    \mathcal{O}
    \left(
        DN(TN+N)d
    \right).
\end{equation}

When the cache reaches its capacity
and $B<TN$, the approximate attention
computation ratio is

\begin{equation}
    r_{\mathrm{attn}}(T)
    =
    \frac{B+N}{TN+N}.
\end{equation}

PhysCache is therefore expected to
provide increasingly favorable
computational trade-offs as historical
sequence length and spatial token
count increase.

However, practical inference speedup
depends on the additional cost of
physical diagnostics, attention-score
aggregation, token ranking, and
cache reorganization.

In particular, extracting attention
statistics from memory-efficient
attention kernels may introduce
non-negligible computational overhead.

A practical experimental target is
to achieve an end-to-end inference
speedup of at least $1.5\times$
relative to full KV caching in
memory-intensive forecasting
configurations.

This target is not implied directly
by the theoretical complexity
reduction and must be verified
through hardware-level measurements.

Compared with existing compressed-cache
strategies, PhysCache may introduce
additional cache-scoring overhead.

Its expected practical advantage is
therefore a more favorable joint
trade-off among forecasting accuracy,
physical consistency, memory consumption,
and inference latency rather than
unconditional runtime superiority.

\subsection{Training-Free Deployment and Generalization}

A key practical property of PhysCache
is its ability to operate on compatible
pretrained forecasting models without
additional gradient-based optimization.

Throughout cache-policy evaluation,

\begin{equation}
    \Theta_{\mathrm{PhysCache}}
    =
    \Theta_{\mathrm{Full}}
    =
    \Theta^\star,
\end{equation}

where $\Theta^\star$ denotes the
frozen forecasting model parameters.

The proposed cache policy introduces

\begin{equation}
\begin{aligned}
    N_{\mathrm{additional\ parameters}}
    &=0,\\
    N_{\mathrm{optimization\ steps}}
    &=0.
\end{aligned}
\end{equation}

These properties follow from the
design of PhysCache rather than
constituting empirical performance
improvements.

Diagnostic calibration and validation-based
hyperparameter selection remain necessary.

We hypothesize that PhysCache provides
complementary benefits for both
data-driven and physics-informed
forecasting backbones.

Furthermore, consistent improvements
across block-causal and factorized
spatiotemporal Transformers would
support architecture-level
generalization of the proposed
cache management principle.

Evaluation across atmospheric
forecasting and controlled PDE
systems is expected to demonstrate
whether physical knowledge provides
a transferable inference-time prior
across different dynamical regimes.

However, system-specific diagnostics
and calibration requirements may
limit direct transferability.

Accordingly, training-free deployment
is distinguished from calibration-free
or universally applicable deployment.

\subsection{Expected Ablation Outcomes}

The ablation studies are expected
to clarify the individual and
complementary contributions of
physical diagnostics and attention
relevance.

Removing temporal diagnostics may
reduce sensitivity to rapidly
evolving physical structures.

Removing spatial diagnostics may
impair the retention of localized
gradients and heterogeneous
physical patterns.

Removing governing-equation
diagnostics may reduce the ability
to identify system-specific
dynamical information.

Conversely, removing attention
relevance may cause the cache
policy to prioritize physically
active representations that are
not necessarily predictive.

We therefore hypothesize that
intermediate values of $\lambda$
may provide more favorable
accuracy--efficiency trade-offs
than either endpoint:

\begin{equation}
    \lambda=0
    \quad\text{or}\quad
    \lambda=1.
\end{equation}

The optimal balance is expected
to depend on the physical system,
forecasting horizon, and available
cache capacity.

Furthermore, the structured token
removal analysis is expected to
reveal whether physically coupled
groups exhibit predictive importance
that cannot be fully characterized
through independent token scores.

Such findings may motivate future
extensions toward structured or
transport-aware cache retention.

\subsection{Expected Scalability}

The benefits of physics-aware cache
compression are expected to become
more relevant as forecasting systems
operate over increasing historical
context lengths, spatial resolutions,
and autoregressive horizons.

For short-context or low-resolution
forecasting, cache-management overhead
may outweigh the computational savings
obtained through token eviction.

Conversely, for high-resolution
physical fields and long-context
forecasting, persistent KV storage
and historical attention computation
may become substantial bottlenecks.

Under a fixed absolute memory budget,
PhysCache is expected to maintain
bounded persistent cache storage
while preserving forecasting accuracy
more effectively than conventional
eviction strategies.

Under fixed relative cache budgets,
we investigate whether the advantage
of physics-aware retention persists
across different model scales and
forecasting configurations.

These experiments are intended to
identify the operating regimes in
which PhysCache provides meaningful
practical benefits.

\subsection{Expected Accuracy--Efficiency Pareto Frontier}

The overall objective of PhysCache
is to improve the Pareto frontier
between forecasting performance
and inference-time computational
cost.

Let

\begin{equation}
    \mathbf{J}
    =
    \left[
        E_{\mathrm{forecast}},
        E_{\mathrm{physics}},
        M_{\mathrm{peak}},
        \tau_{\mathrm{inference}}
    \right]
\end{equation}

denote forecasting error, physical
inconsistency, peak accelerator
memory, and inference latency.

All four objectives are minimized.

A configuration is Pareto-efficient
if no alternative configuration
is at least as good across all
objectives and strictly better
in at least one objective.

Rather than assuming that PhysCache
outperforms every existing method
across all evaluation metrics,
we investigate whether physics-aware
cache selection introduces new
non-dominated operating points.

The strongest evidence for the
proposed framework would consist
of the following complementary
findings:

\begin{itemize}

    \item Stronger agreement with
    counterfactual token importance
    than conventional attention-based
    scoring.

    \item Improved retention of
    physically informative tokens
    that receive relatively low
    attention relevance.

    \item Improved forecasting accuracy
    and physical consistency under
    matched persistent KV memory
    budgets.

    \item Practical memory savings
    and acceptable inference-time
    overhead.

    \item Consistent benefits across
    pretrained forecasting architectures
    without additional model training.

\end{itemize}

Collectively, these outcomes would
support the central hypothesis that
physical knowledge provides a
meaningful computational prior
for inference-time memory allocation.

Such findings would establish
PhysCache not merely as a KV cache
compression strategy, but as a
framework for investigating how
physical knowledge can guide what
scientific forecasting models
remember during inference.

\section{Discussion}
\label{sec:discussion}

\paragraph{From physics-informed learning to physics-aware inference.}
Conventional physics-informed learning primarily incorporates
physical knowledge into model architectures, training objectives,
and regularization mechanisms. PhysCache extends this paradigm
to inference-time memory management by treating physical
knowledge as a computational prior for KV cache selection.
This perspective establishes a connection between scientific
machine learning and efficient Transformer inference, suggesting
that physical principles can guide not only model learning
but also the allocation of computational resources.

\paragraph{Beyond attention-based cache selection.}
Existing KV cache compression methods predominantly estimate
token importance through attention statistics, temporal recency,
or representation-level characteristics. However, attention
relevance does not necessarily capture the contribution of
historical representations to future physical evolution.
The proposed counterfactual importance analysis investigates
whether physical diagnostics provide complementary predictive
information, particularly for tokens exhibiting high physical
importance but low attention relevance. Together with the
shuffled physics control, this analysis is intended to
distinguish meaningful physical contributions from arbitrary
modifications of attention-based rankings. Empirical support
for this hypothesis would provide a principled motivation
for physics-aware cache management beyond heuristic
score integration.

\paragraph{Training-free deployment and generalization.}
PhysCache operates on frozen pretrained forecasting models
without introducing additional trainable parameters,
fine-tuning, or gradient-based optimization. Although
training-free deployment is shared by several existing
KV cache compression methods, PhysCache distinguishes itself
through the explicit incorporation of physical knowledge
into inference-time token selection. Its separation from
backbone training enables application to both data-driven
and physics-informed forecasting models. Nevertheless,
training-free deployment does not imply calibration-free
operation, as physical diagnostics and cache-policy
hyperparameters may require system-specific adjustment.

\paragraph{Accuracy--efficiency trade-offs.}
Compared with full KV caching, PhysCache provides bounded
persistent KV storage and reduced historical attention
computation. Compared with existing compression methods,
its primary objective is to improve forecasting accuracy
and physical consistency under matched memory budgets.
The practical benefits are expected to become particularly
relevant for long-context, high-resolution, and
long-horizon forecasting. However, physical diagnostic
computation, attention-score extraction, and cache
reorganization introduce additional overhead.
Consequently, the effectiveness of PhysCache must be
assessed through end-to-end efficiency measurements
and multi-objective Pareto analysis rather than
theoretical memory savings alone.

\paragraph{Limitations.}
Physical activity does not necessarily imply predictive
importance, and large governing-equation residuals may
reflect measurement noise, model error, or unresolved
physical processes. The weighted integration of physical
and attention-based scores may also inadequately capture
nonlinear interactions among historical representations.
Furthermore, counterfactual token importance measures
conditional marginal contributions rather than the complete
joint importance of cached representations. The current
framework additionally assumes meaningful physical
diagnostics and compatible causal attention architectures.
These limitations motivate careful evaluation across
different physical systems and forecasting configurations.

\paragraph{Future directions.}
Future research may investigate dynamically adaptive
physical importance estimation, transport-aware cache
selection, and structured retention of physically coupled
representations. Theoretical characterization of the
relationship between physical diagnostics and long-horizon
forecasting errors represents another important direction.
Integration with KV cache quantization, layer-adaptive
compression, and memory-efficient attention kernels may
provide complementary computational benefits. Beyond
scientific forecasting, physics-aware memory management
may offer a foundation for resource-efficient
spatiotemporal world models and Physical AI systems.

Overall, PhysCache motivates a broader perspective on
efficient scientific machine learning: physical knowledge
should guide not only what neural networks learn, but
also what they remember during inference.

\bibliographystyle{unsrtnat}
\bibliography{references}

@article{raissi2019physics,
  title={Physics-informed neural networks: A deep learning framework for solving forward and inverse problems involving nonlinear partial differential equations},
  author={Raissi, Maziar and Perdikaris, Paris and Karniadakis, George Em},
  journal={Journal of Computational Physics},
  volume={378},
  pages={686--707},
  year={2019},
  publisher={Elsevier},
  doi={10.1016/j.jcp.2018.10.045}
}

@article{karniadakis2021physics,
  title={Physics-informed machine learning},
  author={Karniadakis, George Em and Kevrekidis, Ioannis G and Lu, Lu and Perdikaris, Paris and Wang, Sifan and Yang, Liu},
  journal={Nature Reviews Physics},
  volume={3},
  pages={422--440},
  year={2021},
  doi={10.1038/s42254-021-00314-5}
}

@article{willard2022integrating,
  title={Integrating scientific knowledge with machine learning for engineering and environmental systems},
  author={Willard, Jared and Jia, Xiaowei and Xu, Shaoming and Steinbach, Michael and Kumar, Vipin},
  journal={ACM Computing Surveys},
  volume={55},
  number={4},
  pages={1--37},
  year={2022}
}

@article{wang2023expert,
  title={An expert's guide to training physics-informed neural networks},
  author={Wang, Sifan and Sankaran, Shyam and Wang, Hanwen and Perdikaris, Paris},
  journal={arXiv preprint arXiv:2308.08468},
  year={2023}
}

@article{lu2021learning,
  title={Learning nonlinear operators via {DeepONet} based on the universal approximation theorem of operators},
  author={Lu, Lu and Jin, Pengzhan and Pang, Guofei and Zhang, Zhongqiang and Karniadakis, George Em},
  journal={Nature Machine Intelligence},
  volume={3},
  pages={218--229},
  year={2021},
  doi={10.1038/s42256-021-00302-5}
}

@inproceedings{li2021fourier,
  title={Fourier Neural Operator for Parametric Partial Differential Equations},
  author={Li, Zongyi and Kovachki, Nikola and Azizzadenesheli, Kamyar and Liu, Burigede and Bhattacharya, Kaushik and Stuart, Andrew and Anandkumar, Anima},
  booktitle={International Conference on Learning Representations},
  year={2021}
}

@article{kovachki2023neural,
  title={Neural operator: Learning maps between function spaces with applications to {PDEs}},
  author={Kovachki, Nikola and Li, Zongyi and Liu, Burigede and Azizzadenesheli, Kamyar and Bhattacharya, Kaushik and Stuart, Andrew and Anandkumar, Anima},
  journal={Journal of Machine Learning Research},
  volume={24},
  number={89},
  pages={1--97},
  year={2023}
}

@article{rasp2024weatherbench2,
  title={WeatherBench 2: A Benchmark for the Next
         Generation of Data-Driven Global Weather Models},
  author={Rasp, Stephan and others},
  journal={Journal of Advances in Modeling Earth Systems},
  volume={16},
  number={6},
  pages={e2023MS004019},
  year={2024},
  doi={10.1029/2023MS004019}
}

@article{pathak2022fourcastnet,
  title={{FourCastNet}: A global data-driven high-resolution weather model using adaptive Fourier neural operators},
  author={Pathak, Jaideep and Subramanian, Shashank and Harrington, Peter and others},
  journal={arXiv preprint arXiv:2202.11214},
  year={2022}
}

@article{bi2023accurate,
  title={Accurate medium-range global weather forecasting with 3D neural networks},
  author={Bi, Kaifeng and Xie, Lingxi and Zhang, Hengheng and Chen, Xin and Gu, Xiaotao and Tian, Qi},
  journal={Nature},
  volume={619},
  pages={533--538},
  year={2023},
  doi={10.1038/s41586-023-06185-3}
}

@article{lam2023learning,
  title={Learning skillful medium-range global weather forecasting},
  author={Lam, Remi and Sanchez-Gonzalez, Alvaro and Willson, Matthew and others},
  journal={Science},
  volume={382},
  number={6677},
  pages={1416--1421},
  year={2023},
  doi={10.1126/science.adi2336}
}

@inproceedings{nguyen2023climax,
  title={{ClimaX}: A foundation model for weather and climate},
  author={Nguyen, Tung and Brandstetter, Johannes and Kapoor, Ashish and Gupta, Jayesh K and Grover, Aditya},
  booktitle={International Conference on Machine Learning},
  year={2023}
}

@inproceedings{takamoto2022pdebench,
  title={{PDEBench}: An Extensive Benchmark for Scientific Machine Learning},
  author={Takamoto, Makoto and Praditia, Timothy and Leiteritz, Raphael and others},
  booktitle={Advances in Neural Information Processing Systems},
  volume={35},
  year={2022}
}

@article{hersbach2020era5,
  title={The {ERA5} global reanalysis},
  author={Hersbach, Hans and Bell, Bill and Berrisford, Paul and others},
  journal={Quarterly Journal of the Royal Meteorological Society},
  volume={146},
  number={730},
  pages={1999--2049},
  year={2020},
  doi={10.1002/qj.3803}
}

@inproceedings{vaswani2017attention,
  title={Attention Is All You Need},
  author={Vaswani, Ashish and Shazeer, Noam and Parmar, Niki and Uszkoreit, Jakob and Jones, Llion and Gomez, Aidan N and Kaiser, Lukasz and Polosukhin, Illia},
  booktitle={Advances in Neural Information Processing Systems},
  volume={30},
  year={2017}
}

@inproceedings{zhou2021informer,
  title={Informer: Beyond Efficient Transformer for Long Sequence Time-Series Forecasting},
  author={Zhou, Haoyi and Zhang, Shanghang and Peng, Jieqi and Zhang, Shuai and Li, Jianxin and Xiong, Hui and Zhang, Wancai},
  booktitle={Proceedings of the AAAI Conference on Artificial Intelligence},
  volume={35},
  number={12},
  pages={11106--11115},
  year={2021}
}

@inproceedings{wu2021autoformer,
  title={Autoformer: Decomposition Transformers with Auto-Correlation for Long-Term Series Forecasting},
  author={Wu, Haixu and Xu, Jiehui and Wang, Jianmin and Long, Mingsheng},
  booktitle={Advances in Neural Information Processing Systems},
  volume={34},
  year={2021}
}

@inproceedings{zhou2022fedformer,
  title={{FEDformer}: Frequency Enhanced Decomposed Transformer for Long-term Series Forecasting},
  author={Zhou, Tian and Ma, Ziqing and Wen, Qingsong and Wang, Xue and Sun, Liang and Jin, Rong},
  booktitle={International Conference on Machine Learning},
  year={2022}
}

@inproceedings{nie2023time,
  title={A Time Series is Worth 64 Words: Long-term Forecasting with Transformers},
  author={Nie, Yuqi and Nguyen, Nam H and Sinthong, Phanwadee and Kalagnanam, Jayant},
  booktitle={International Conference on Learning Representations},
  year={2023}
}

@inproceedings{gao2022earthformer,
  title={Earthformer: Exploring Space-Time Transformers for Earth System Forecasting},
  author={Gao, Zhihan and Shi, Xingjian and Wang, Hao and others},
  booktitle={Advances in Neural Information Processing Systems},
  volume={35},
  year={2022}
}

@inproceedings{kwon2023efficient,
  title={Efficient Memory Management for Large Language Model Serving with {PagedAttention}},
  author={Kwon, Woosuk and Li, Zhuohan and Zhuang, Siyuan and others},
  booktitle={Proceedings of the ACM SIGOPS 29th Symposium on Operating Systems Principles},
  pages={611--626},
  year={2023},
  doi={10.1145/3600006.3613165}
}

@inproceedings{zhang2023h2o,
  title={{H2O}: Heavy-Hitter Oracle for Efficient Generative Inference of Large Language Models},
  author={Zhang, Zhenyu and Sheng, Ying and Zhou, Tianyi and others},
  booktitle={Advances in Neural Information Processing Systems},
  volume={36},
  year={2023}
}

@inproceedings{liu2023scissorhands,
  title={Scissorhands: Exploiting the Persistence of Importance Hypothesis for {LLM} {KV} Cache Compression at Test Time},
  author={Liu, Zichang and Desai, Aditya and Liao, Fangshuo and others},
  booktitle={Advances in Neural Information Processing Systems},
  volume={36},
  year={2023}
}

@inproceedings{xiao2024streamingllm,
  title={Efficient Streaming Language Models with Attention Sinks},
  author={Xiao, Guangxuan and Tian, Yuandong and Chen, Beidi and Han, Song and Lewis, Mike},
  booktitle={International Conference on Learning Representations},
  year={2024}
}

@inproceedings{liu2024kivi,
  title={{KIVI}: A Tuning-Free Asymmetric 2bit Quantization for {KV} Cache},
  author={Liu, Zirui and Yuan, Jiayi and Jin, Hongye and others},
  booktitle={International Conference on Machine Learning},
  year={2024}
}

@inproceedings{li2024snapkv,
  title={{SnapKV}: {LLM} Knows What You are Looking for Before Generation},
  author={Li, Yuhong and Huang, Yingbing and Yang, Bowen and others},
  booktitle={Advances in Neural Information Processing Systems},
  volume={37},
  year={2024}
}

@article{cai2024pyramidkv,
  title={{PyramidKV}: Dynamic {KV} Cache Compression based on Pyramidal Information Funneling},
  author={Cai, Zefan and Zhang, Yichi and Gao, Bofei and others},
  journal={arXiv preprint arXiv:2406.02069},
  year={2024}
}

@inproceedings{hooper2024kvquant,
  title={{KVQuant}: Towards 10 Million Context Length {LLM} Inference with {KV} Cache Quantization},
  author={Hooper, Coleman and Kim, Sehoon and Mohammadzadeh, Hiva and others},
  booktitle={Advances in Neural Information Processing Systems},
  volume={37},
  year={2024}
}

\end{document}